\documentclass{article}
\usepackage{ijcai27}

\usepackage{amssymb}
\usepackage{times}
\usepackage{soul}
\usepackage{url}
\usepackage[hidelinks]{hyperref}
\usepackage[utf8]{inputenc}
\usepackage[small]{caption}
\usepackage{graphicx}
\usepackage{amsmath}
\usepackage{amsthm}
\usepackage{booktabs}
\usepackage{algorithm}
\usepackage{algorithmic}
\usepackage[switch]{lineno}
\usepackage[table]{xcolor}
\usepackage{tabularx}

\title{VolSDEFactor: Learning Symbolic Factors for Stochastic Volatility Forecasting}

\author{
	Sayan Dhan$^1$
	\and
	Selvaraju Natarajan$^1$\\
	\affiliations
	$^1$Department of Mathematics, Indian Institute of Technology Guwahati, Guwahati 781039, Assam, India\\
	\emails
	\{s.dhan, nselvaraju\}@iitg.ac.in
}

\usepackage{multirow,adjustbox}

\begin{document}
	
	\maketitle
	
	\begin{abstract}
		Accurate financial volatility forecasts help investors assess market risk and make informed investment decisions. While symbolic factor discovery has advanced stock return prediction, its integration with stochastic volatility modelling remains less explored. We propose VolSDEFactor, a framework that integrates symbolic factor discovery with stochastic volatility forecasting. A grammar masked policy uses a shared structure aware Transformer to generate formulas conditioned on partial expressions, retained factors, and their fitted decoder coefficients. The discovered factors parameterize a local Ornstein-Uhlenbeck process whose analytic conditional moments yield forward volatility forecasts. The policy learns from improvements in cross-sectional forecasting performance after refitting trial factor pools. Empirically, VolSDEFactor achieves the highest mean IC and ICIR and the lowest QLIKE across four Chinese equity universes compared with ten baselines, while using 97\% fewer formula discovery attempts and a 60\% smaller factor pool capacity compared with recent symbolic alpha discovery baselines.
	\end{abstract}
	
	\section{Introduction}
	\label{sec:introduction}

	Financial volatility forecasting is important for risk management,
	portfolio allocation, and financial decision-making. Accurate
	forecasts help investors assess future return variability and compare
	relative risk across assets. However, financial markets exhibit
	nonlinear temporal dependencies, persistent volatility, and sudden
	changes in return variability, making accurate forecasting challenging
	\cite{engle1982autoregressive}.
	
	Traditional statistical models, such as generalized autoregressive
	conditional heteroskedasticity (GARCH) and heterogeneous
	autoregressive (HAR) models, have been widely used for volatility
	forecasting~\cite{bollerslev1986generalized,corsi2009simple}. However,
	their predefined parametric structures and stationarity
	requirements in standard formulations limit their flexibility
	in representing nonlinear and evolving relationships in financial data.
	To address these limitations, machine learning approaches, such as
	multilayer perceptrons (MLPs), have been used to learn nonlinear
	predictive relationships directly from historical observations
	\cite{murtagh1991multilayer}. Neural ordinary and stochastic differential
	equations (Neural ODEs and Neural SDEs) further extend neural
	modelling to continuous-time deterministic and stochastic dynamics
	\cite{chen2018neural,kidger2021neural}. More recently,
	Transformer-based models, such as Crossformer and iTransformer,
	have been developed to learn dependencies across temporal and
	variable dimensions \cite{zhang2023crossformer,liu2024itransformer}.
	Although these models provide flexible representations of market
	dynamics, their learned features are generally difficult to
	interpret as explicit mathematical factors.
	
	Symbolic factor discovery provides an alternative approach by
	constructing mathematical expressions from historical market
	observations. AlphaGen uses reinforcement learning to discover
	collections of complementary factors that improve downstream
	prediction \cite{yu2023generating}. GenePro uses genetic programming
	to search for symbolic expressions \cite{virgolin2024genepro}.
	More recently, AlphaQCM introduces distributional reinforcement
	learning for alpha discovery \cite{zhu2025alphaqcm}, while AlphaSAGE
	combines structure aware expression encoding with generative flow
	networks \cite{chen2026alphasage}. AlphaRJM further incorporates
	reward-jump memory and stochastic return modelling to guide symbolic
	factor discovery \cite{dhan2026alpharjm}. However, these symbolic
	alpha discovery methods primarily focus on stock return prediction.
	In volatility forecasting, the forecasting model must estimate both
	cross-sectional differences in future return variability and the
	magnitude of volatility over a future horizon. Moreover, the
	usefulness of a symbolic factor depends on the existing factor pool
	and how the forecasting model incorporates these factors.
	
	To address these considerations, we propose VolSDEFactor, a
	framework that integrates symbolic factor discovery with stochastic
	volatility forecasting. A shared structure aware Transformer encodes
	partial expressions and retained factors, while a grammar masked
	policy generates candidate formulas conditioned on the existing
	factor pool and its fitted decoder coefficients. The discovered
	factors parameterize the long-run level and diffusion of a local
	Ornstein-Uhlenbeck (OU) process for the log second moment of returns.
	The mean-reverting dynamics describe the evolution of the latent
	log second moment, while analytic conditional moments yield forward
	volatility forecasts without numerical SDE simulation. The decoder
	is fitted using composite Gaussian quasi-likelihood, and the policy
	learns from improvements in cross-sectional forecasting performance
	after refitting trial factor pools. This formulation allows symbolic
	factor discovery to account for both interactions among retained
	factors and their fitted effects within the stochastic decoder.
	
	We evaluate VolSDEFactor against ten forecasting and symbolic
	discovery baselines across four Chinese equity universes:
	CSI300, CSI500, CSI800, and CSI1000. Experimental results show that VolSDEFactor achieves the highest
	mean information coefficient (IC) and information coefficient
	information ratio (ICIR), as well as the lowest quasi-likelihood
	loss (QLIKE), across all four equity universes. Notably, VolSDEFactor achieves these results with 97\% fewer
	formula-discovery attempts and a 60\% smaller factor pool
	capacity than recent symbolic alpha discovery methods,
	AlphaQCM and AlphaSAGE.
	
	The main contributions of this work are summarized as follows:
	
	\begin{itemize}
		
		\item We introduce a grammar masked symbolic factor discovery framework that uses a shared structure aware Transformer to generate formulas conditioned on partial expressions, retained factors, and their fitted decoder coefficients.
		
		\item We propose a factor conditioned OU decoder that models
		the evolution of latent log second moments through mean-reverting
		stochastic dynamics and derives forward volatility forecasts
		using analytic conditional moments.
		
		\item We develop a decoder aware factor assessment procedure
		that evaluates candidate formulas by refitting trial factor
		pools, limits the number of replacement trials through an
		ablation-based shortlist, and selects the final factor pool
		using a separate chronological validation period.
		
	\end{itemize}
	
	\section{Related Work}
	\label{sec:related}
	
	\paragraph{Volatility forecasting.}
	The GARCH model captures time varying volatility by incorporating past squared return shocks and conditional variances~\cite{bollerslev1986generalized}. while HAR combines volatility measures across multiple time scales~\cite{corsi2009simple}. To capture nonlinear dependencies, DeepVol uses dilated causal convolutions to learn representations
	from high frequency observations~\cite{moreno2024deepvol}.
	More recently, Crossformer uses attention to model temporal and inter-variable
	dependencies~\cite{zhang2023crossformer}, while iTransformer
	focuses on learning relationships among variables through
	attention~\cite{liu2024itransformer}. However, these approaches do not explicitly discover symbolic factors for stochastic volatility forecasting.
	
	\paragraph{Continuous time modelling.}
	Neural ODEs model continuous time hidden state dynamics~\cite{chen2018neural}, while Neural SDEs incorporate stochastic diffusion into latent dynamics~\cite{kidger2021neural}.
	Unlike general Neural SDEs, the Ornstein-Uhlenbeck (OU) process
	provides explicit mean reversion and analytically tractable conditional moments~\cite{gillespie1996exact}. VolSDEFactor parameterizes these stochastic dynamics through discovered symbolic factors.
	
	\paragraph{Symbolic factor discovery.}
	AlphaGen uses reinforcement learning to discover complementary factor collections~\cite{yu2023generating}, while GenePro searches symbolic expressions through genetic programming~\cite{virgolin2024genepro}. AlphaQCM introduces distributional reinforcement learning~\cite{zhu2025alphaqcm}, and AlphaSAGE combines structure aware encoding with generative flow networks~\cite{chen2026alphasage}. AlphaRJM further incorporates reward-jump memory and stochastic return modelling to guide symbolic search~\cite{dhan2026alpharjm}. Unlike return-oriented alpha discovery methods, VolSDEFactor evaluates symbolic factors by their contribution to volatility forecasting after refitting the stochastic decoder.
	
	\section{Methodology}
	\label{sec:methodology}
	
\subsection{Problem Formulation}
Let $i$ denote the asset index and $t$ denote the forecast origin. Let $\mathcal I_t$ be the sigma-field representing all information available at the end of trading session $t$.
The historical market data $\mathbf X_t$ include open, high, low, close, volume, and volume-weighted average price (VWAP) up to time $t$. Given the positive adjusted closing price
$P_{i,t}$, the log return of asset $i$ at time $t$ is defined as $r_{i,t}=\log(P_{i,t}/P_{i,t-1})$. For a forecasting horizon $H>1$, let
$\bar r_{i,t}^{(H)}=H^{-1}\sum_{k=1}^{H}r_{i,t+k}$
denote the mean log return over the next $H$ trading sessions. We define the forward sample variance $V_{i,t}^{(H)}$ and the corresponding volatility $\sigma_{i,t}^{(H)}$ as

\begin{equation}\label{eq:target}
    \begin{aligned}
        V_{i,t}^{(H)}&=\frac{1}{H-1}\sum_{k=1}^{H}
        \bigl(r_{i,t+k}-\bar r_{i,t}^{(H)}\bigr)^2,\\
        \sigma_{i,t}^{(H)}&=\sqrt{V_{i,t}^{(H)}}.
    \end{aligned}
\end{equation}

The objective is to forecast $\sigma_{i,t}^{(H)}$ using only the information contained in $\mathcal I_t$. The state proxy $S_{i,t}$ is defined as the sample variance of the most recent $L_0>1$ log returns observed up to time $t$. Let $\mathcal A_t$ denote the set of eligible assets for factor construction and $\mathcal B_t^{(H)}\subseteq\mathcal A_t$ the set of assets with complete forward volatility labels. Both sets are defined independently of the candidate formulas. The data are partitioned chronologically into four disjoint sets $D_{\rm fit}$, $D_{\rm search}$, $D_{\rm val}$, and
$D_{\rm test}$ for decoder fitting, factor discovery, model selection, and testing, respectively.
	
\subsection{Model Architecture}
VolSDEFactor consists of a structure aware Transformer, a pool conditioned symbolic discovery policy, and a factor-conditioned stochastic decoder. At discovery attempt $m$, let
$\mathcal F_m=\{f_j\}_{j=1}^{K_m}$ denote the current factor pool containing $K_m$ formulas in canonical string order, with a maximum capacity of $C$. The decoder parameters are denoted by $\theta=(b_\ell,\mathbf w,b_\nu,\mathbf u,\kappa)$. The parameter pairs $(b_\ell,\mathbf w)$ and $(b_\nu,\mathbf u)$ represent the intercepts and factor loadings for the log level and raw diffusion projection, respectively, where $w_j$ and $u_j$ are the loadings associated with factor $f_j$. The shared mean reversion rate is $\kappa>0$. Let $Q_H(\mathcal F_m)$ denote the stored information coefficient
(IC) of the current pool evaluated using its fitted decoder (Eq.~\eqref{eq:ic}).
	
\paragraph{Structure aware Transformer.}
Symbolic expressions contain both sequential and hierarchical relationships among tokens. To capture these relationships, we use a shared Transformer encoder $E_\phi$ to encode the partial expression $\mathcal G_{m,n}$ and each retained formula separately. Here, $\mathcal G_{m,n}$ consists of $n$ tokens in postfix notation. Each token is represented by its identity $a_j$, position $j$, type $\tau_j$, and syntactic depth $d_j$. A learned relation bias incorporates syntactic relationships into the attention mechanism. The token representations and attention logits are defined as
\begin{equation}\label{eq:encoder}
    \begin{aligned}
        \mathbf h_j &=
        \mathbf e_{\rm tok}(a_j)+\mathbf e_{\rm pos}(j)
        +\mathbf e_{\rm type}(\tau_j)+\mathbf e_{\rm depth}(d_j),\\
        A_{ab}^{(h)} &=
        \frac{q_h(\mathbf h_a^{\rm in})^\top
        k_h(\mathbf h_b^{\rm in})}{\sqrt{d_h}}
        +\beta_h\bigl(\rho(a,b)\bigr).
    \end{aligned}
\end{equation}

Here, $q_h$ and $k_h$ denote the affine query and key projections of attention head $h$ with dimension $d_h$, while $\mathbf h_a^{\rm in}$ and $\mathbf h_b^{\rm in}$ denote the input representations at positions $a$ and $b$ in the current attention layer. The relation $\rho(a,b)$ describes the structural relationship between tokens in the expression tree, including self, parent, child, sibling, non-immediate ancestor, non-immediate descendant, and other relations. The relation bias $\beta_h$ is learned separately for each attention layer and head. The encoder uses padding-masked attention, residual connections, feed-forward layers, and layer normalization. The final expression representation is obtained by averaging the representations of nonpadding tokens, with a zero vector used for an empty expression.

\paragraph{Pool conditioned generation.}
The predictive contribution of a symbolic factor depends on the factors already retained in the pool and their effects within the forecasting model. To account for this dependence, we condition the discovery policy on the encoded formulas and their fitted decoder coefficients. Let $[\cdot;\cdot]$ denote concatenation, and let $\varphi_\psi$ and $\rho_\psi$ be learnable mapping functions with parameters $\psi$. The decoder context is defined as $\mathbf c_m=[K_m/C;b_\ell;b_\nu;\log\kappa]$. Let $L(\cdot)$ denote the required lookback and $T_{\max}$ the maximum expression length. The observation $\mathbf x_{m,n}$ contains the partial expression, retained formulas, decoder parameters, pool score, and construction progress. The pool representation $\mathbf p_m$ and shared feature representation $\mathbf h_\omega$ are defined as

\begin{equation}\label{eq:pool}
    \begin{aligned}
        \overline{\mathbf v}_m
        &=\frac{1}{K_m}\sum_{j=1}^{K_m}
        \varphi_\psi([E_\phi(f_j);w_j;u_j]),\\
        \mathbf p_m
        &=\rho_\psi([\overline{\mathbf v}_m;\mathbf c_m]),\\
        \mathbf h_\omega(\mathbf x_{m,n})
        &=\bigl[E_\phi(\mathcal G_{m,n});\mathbf p_m;
        Q_H(\mathcal F_m);\\
        &\hspace{1.5em}n/T_{\max};
        L(\mathcal G_{m,n})/L_{\rm cap}\bigr].
    \end{aligned}
\end{equation}

Here, $\overline{\mathbf v}_m$ aggregates the representations of the retained factors and their decoder loadings. For an empty pool, $\mathbf p_m$ is represented by a learned vector. The shared representation $\mathbf h_\omega(\mathbf x_{m,n})$ is passed to separate
actor and critic heads. The actor uses a masked softmax to define the token selection policy $\pi_\omega$, while the critic $v_\omega$ estimates the expected terminal reward. The parameters $\omega$ include $\phi$, $\psi$, and the parameters of both heads.
    
\begin{figure*}[t]
		\centering
		\includegraphics[width=\textwidth]{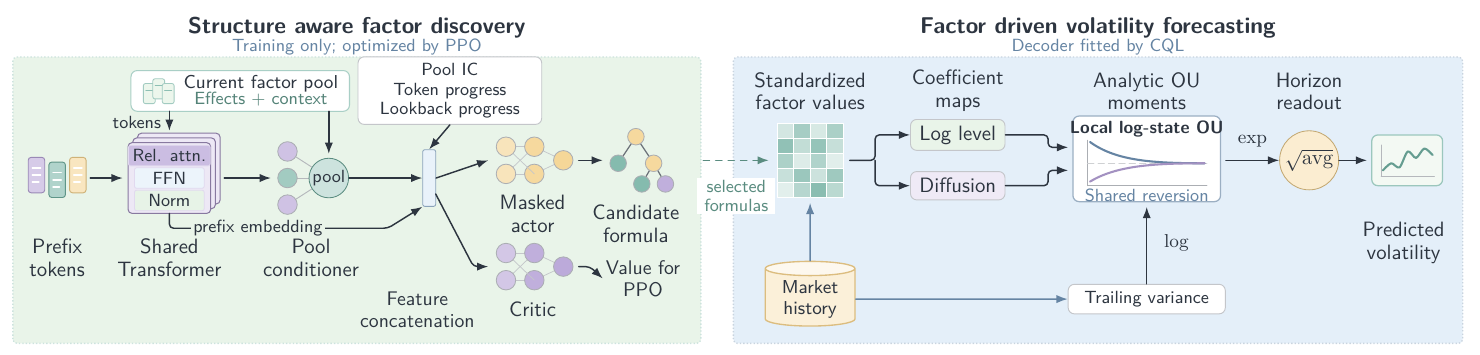}
		\caption{Architectural overview of VolSDEFactor.}
		\label{fig:architecture}
\end{figure*}
	
\paragraph{Symbolic construction.}
To ensure that generated formulas are syntactically valid and depend on market information, the policy constructs expressions
token by token in postfix notation using a stack based grammar. A binary flag tracks dependence on market features, while the grammar mask enforces operand compatibility, expression length, and the maximum lookback $L_{\rm cap}$. A valid formula terminates with a single flagged expression on the stack. Completed formulas are evaluated using historical market data and numerically protected operators. Incomplete expressions and formulas with nonfinite required outputs are rejected.

Since symbolic factors may differ in scale, we standardize their values across assets before passing them to the stochastic decoder. Let $f(\mathbf X_t)_i$ denote the raw factor value for asset $i$, and let $\bar f_t$ and $s_t^f$ denote its cross-sectional mean and sample standard deviation over $\mathcal A_t$, respectively. The standardized factor value is defined as

\begin{equation}\label{eq:standardize}
    z_{i,t}^{f}=\operatorname{clip}\!\left(
    \frac{f(\mathbf X_t)_i-\bar f_t}{s_t^f},-c_z,c_z\right),
\end{equation}

where $\operatorname{clip}(x,l,u)$ restricts $x$ to $[l,u]$ and $c_z>0$ is the clipping bound. Singleton and numerically constant cross sections are mapped to zero, while empty cross sections provide no values. For a factor pool $\mathcal F$, $\mathbf z_{i,t}^{\mathcal F}$ contains the standardized factor values in canonical formula order. Detailed grammar and lookback rules are provided in the supplementary material.
	
\paragraph{Stochastic decoding.}
The discovered symbolic factors provide information about future
volatility, while historical return variance reflects the current
market state. To combine these sources of information, we introduce
a factor-conditioned Ornstein-Uhlenbeck (OU) decoder that models
the evolution of the latent log second moment of returns through
mean-reverting stochastic dynamics. The standardized factor values
$\mathbf z_{i,t}^{\mathcal F}$ determine the long-run level and
diffusion, while the historical variance $S_{i,t}$ initializes the
latent state. Specifically, the decoder parameters are defined as

\begin{equation}\label{eq:decoder}
    \begin{aligned}
        \ell_{i,t}
        &=b_\ell+\mathbf w^\top\mathbf z_{i,t}^{\mathcal F},\\
        \nu_{i,t}
        &=\bar\nu\operatorname{sigmoid}
        \bigl(b_\nu+\mathbf u^\top\mathbf z_{i,t}^{\mathcal F}\bigr),\\
        \zeta_{i,t}
        &=\log(S_{i,t}+\varepsilon_V),\quad
        \mu_{i,t}=\ell_{i,t}-\frac{\nu_{i,t}^2}{4\kappa}.
    \end{aligned}
\end{equation}

Here, $\ell_{i,t}$ denotes the log of the stationary mean of
the exponentiated state, $\nu_{i,t}$ is the diffusion coefficient,
$\zeta_{i,t}$ is the initial log state, and $\mu_{i,t}$ is the
OU equilibrium mean. The sigmoid function bounds the diffusion
by $\bar\nu>0$, while $\varepsilon_V>0$ ensures numerical
stability. The shared mean-reversion rate $\kappa$ is bounded
away from zero through a sigmoid parameterization.

For elapsed time $s\geq0$ measured in trading sessions, the
latent log second moment $Z_{i,t}(s)$ evolves according to

\begin{equation}\label{eq:ou}
    \begin{aligned}
        dZ_{i,t}(s)
        &=\kappa\bigl(\mu_{i,t}-Z_{i,t}(s)\bigr)ds
        +\nu_{i,t}\,dW_{i,t}(s),\\
        Z_{i,t}(0)&=\zeta_{i,t},
    \end{aligned}
\end{equation}

where $W_{i,t}$ is a standard Brownian motion with future
increments independent of $\mathcal I_t$. The coefficients
remain fixed within each forecast. This formulation allows
the latent state to evolve from its historical level toward
a factor dependent equilibrium while accounting for stochastic
variation.

The OU process admits analytic conditional moments, allowing
volatility forecasts to be computed without numerical SDE
simulation~\cite{gillespie1996exact}. Let $a_k=e^{-\kappa k}$ and
$\eta_{i,t,k}=\log\mathbb E_\theta
[e^{Z_{i,t}(k)}\mid\mathcal I_t]$, where $\mathbb E_\theta$
denotes expectation under the conditional OU model.
The forward variance proxy and volatility forecast are
obtained as

\begin{equation}\label{eq:forecast}
    \begin{aligned}
        \eta_{i,t,k}
        &=\ell_{i,t}+(\zeta_{i,t}-\ell_{i,t})a_k\\
        &\quad+\frac{\nu_{i,t}^2}{4\kappa}(a_k-a_k^2),\\
        \widehat V_{i,t}^{(H)}
        &=\frac{1}{H}\sum_{k=1}^{H}e^{\widetilde\eta_{i,t,k}},
        \quad
        \widehat\sigma_{i,t}^{(H)}
        =\sqrt{\widehat V_{i,t}^{(H)}}.
    \end{aligned}
\end{equation}

Here, $\widetilde\eta_{i,t,k}
=\operatorname{clip}(\eta_{i,t,k},\eta_-,\eta_+)$,
with $\eta_-<\eta_+$, ensures numerical stability.
When clipping is inactive, $\widehat V_{i,t}^{(H)}$
equals $\mathbb E[V_{i,t}^{(H)}\mid\mathcal I_t]$ if
the predicted second moments match the true conditional
second moments and future returns have zero conditional
cross-products. However, its square root generally differs
from the conditional mean of sample volatility.
	
\subsection{Training}
The training procedure combines stochastic decoder fitting with
reinforcement learning based symbolic factor discovery. The decoder
learns the relationship between the retained factors and future
return variability, while the discovery policy generates formulas
that improve the forecasting performance of the fitted decoder.

\paragraph{Decoder fitting.}
Given a factor pool $\mathcal F$, the decoder parameters $\theta$
are estimated by minimizing the penalized composite Gaussian
second moment quasi-likelihood (CQL) loss. For a fitting period $D$,
let $\mathcal O_D^{(H)}$ denote the set of eligible asset--origin
pairs with complete forward returns within $D$. The loss is
defined as

\begin{equation}\label{eq:cql}
    \begin{aligned}
        \mathcal L_H(\theta;\mathcal F,D)
        ={}&\frac{1}{2H|\mathcal O_D^{(H)}|}
        \sum_{(i,t)\in\mathcal O_D^{(H)}}\sum_{k=1}^{H}\\
        &\quad\bigl[\widetilde\eta_{i,t,k}
        +r_{i,t+k}^2e^{-\widetilde\eta_{i,t,k}}\bigr]\\
        &+\lambda_w\|\mathbf w\|^2
        +\lambda_u\|\mathbf u\|^2.
    \end{aligned}
\end{equation}

Here, $\lambda_w,\lambda_u\geq0$ are regularization coefficients
and $\|\cdot\|$ denotes the Euclidean norm.
The fitting procedure $\operatorname{Fit}(\mathcal F,D)$ uses
multiple seeded restarts with fixed optimization budgets and
zero-centered initialization of the level intercept and factor
loadings. The restart with the lowest finite penalized loss is
selected. A fit is rejected if all restarts fail or the selected
decoder exceeds the prescribed clipping rate. During factor
discovery, the decoder is fitted on $D_{\rm fit}$.

\paragraph{Decoder-aware factor assessment.}
While the decoder learns conditional second moments through
CQL, the discovery policy aims to improve cross-sectional
volatility forecasts. We therefore evaluate each candidate
factor according to its contribution to the forecasting
performance of the retained pool after decoder refitting.
For a scoring period $D$, let $\mathcal T_H(D)$ denote the
set of valid evaluation dates. The pool score is defined as
the mean daily information coefficient (IC):

\begin{equation}\label{eq:ic}
    \begin{aligned}
        Q_H(\mathcal F,\theta;D)
        &=\frac{1}{|\mathcal T_H(D)|}
        \sum_{t\in\mathcal T_H(D)}
        \operatorname{Corr}_{i\in\mathcal B_t^{(H)}}\\
        &\hspace{2em}
        \bigl(\widehat\sigma_{i,t}^{(H)},
        \sigma_{i,t}^{(H)}\bigr).
    \end{aligned}
\end{equation}

Here, $\operatorname{Corr}$ denotes the Pearson correlation,
with zero assigned to numerically constant predictions on
valid dates. The search state $\mathcal S$ stores the current
pool $\mathcal F$, fitted decoder $\theta$, search score $Q$,
and the history $\mathcal H_{\rm acc}$ of all accepted formulas,
including those subsequently removed. The search begins by
fitting an empty pool on $D_{\rm fit}$ and evaluating it on
$D_{\rm search}$.

For each candidate formula $f$, the assessment procedure
$\operatorname{Assess}_J(\mathcal S,f)$ first rejects invalid
or previously accepted formulas. If the pool is below capacity,
the candidate is added to form a trial pool
$\mathcal F\cup\{f\}$. Otherwise, each retained factor is
temporarily removed from the log level and raw diffusion
projection while keeping the remaining decoder parameters fixed.
The removals are ranked by their search IC, and the best
$\min(J,C)$ are selected to construct replacement pools.
Each trial pool is fitted independently on $D_{\rm fit}$
and evaluated on $D_{\rm search}$. Numerical failure in any
trial invalidates the attempt. At capacity, the best replacement
is compared with the current pool, which is retained in case
of an exact tie.

Let $Q_m^\star$ denote the score of the augmented pool below
capacity or the selected option at capacity. The improvement
$\Delta_m$ and terminal reward $R_m$ are defined as

\begin{equation}\label{eq:reward}
    \begin{aligned}
        \Delta_m&=Q_m^\star-Q_H(\mathcal F_m),\\
        R_m&=\operatorname{clip}\!\left(
        \frac{\Delta_m-\delta_{\rm acc}}{s_R},-c_R,c_R\right).
    \end{aligned}
\end{equation}

Here, $\delta_{\rm acc}>0$ is the acceptance margin,
$s_R>0$ is the reward scale, and $c_R>0$ is the reward bound.
A valid candidate is accepted only if
$\Delta_m>\delta_{\rm acc}$, updating the retained pool,
decoder, score, and acceptance history. Invalid candidates
receive a fixed negative reward, while unsuccessful attempts
leave the search state unchanged.
	
\paragraph{Policy optimization.}
The discovery policy learns from the terminal reward $R_m$
obtained after evaluating each candidate formula. The procedure
$\operatorname{MaskedRollout}(\omega,\mathcal S)$ generates a
candidate and records its trajectory $\tau$, including
observations, actions, masks, behavior log probabilities,
and critic values. Completed trajectories are stored in
the transition buffer $\mathcal U$, with the behavior
parameters fixed during collection. Policy updates occur
at episode boundaries when the transition threshold or
discovery budget $B$ is reached.

Since a formula can be evaluated only after its construction,
intermediate rewards are zero, and both the discount factor
and advantage decay parameter are set to one. For transition
$b$ in attempt $m$, let $\mathbf x_b$, $a_b$, and $M_b$ denote
its observation, action, and grammar mask, respectively.
Let $\pi_{\rm old}$ and $v_{\rm old}$ denote the behavior
policy and critic. The return $\widehat G_b$, advantage
$\widehat A_b$, and importance ratio $\varrho_b$ are defined as

\begin{equation}\label{eq:ppo-targets}
    \begin{aligned}
        \widehat G_b&=R_m,\qquad
        \widehat A_b=R_m-v_{\rm old}(\mathbf x_b),\\
        \varrho_b&=\frac{\pi_\omega(a_b\mid\mathbf x_b,M_b)}
        {\pi_{\rm old}(a_b\mid\mathbf x_b,M_b)}.
    \end{aligned}
\end{equation}

To control policy updates while encouraging exploration,
we use proximal policy optimization
(PPO)~\cite{schulman2017proximal}. Let $\epsilon_\pi\in(0,1)$
be the clipping parameter and define
$\bar\varrho_b=\operatorname{clip}
(\varrho_b,1-\epsilon_\pi,1+\epsilon_\pi)$.
The PPO loss is

\begin{equation}\label{eq:ppo}
    \begin{aligned}
        \mathcal L_{\rm PPO}
        =\frac{1}{|\mathcal U|}\sum_{b\in\mathcal U}\Bigl[
        &-\min\{\varrho_b\widehat A_b,
        \bar\varrho_b\widehat A_b\}\\
        &+c_v\bigl(v_\omega(\mathbf x_b)-\widehat G_b\bigr)^2\\
        &-c_e\mathcal H
        \bigl(\pi_\omega(\cdot\mid\mathbf x_b,M_b)\bigr)
        \Bigr],
    \end{aligned}
\end{equation}

where $\mathcal H$ denotes the masked policy entropy, and
$c_v$ and $c_e$ are the critic and entropy weights,
respectively. During optimization, the feature representations
are recomputed from the stored observations, while the behavior
probabilities and targets remain fixed. The policy parameters
$\omega$ are updated using unnormalized advantages without
propagating gradients through the CQL loss. The discovery
budget $B$ includes both valid and invalid attempts.
	
	\begin{algorithm}[!t]
		\caption{VolSDEFactor training and selection}
		\label{alg:volsdefactor}
		\noindent\textbf{Input:} Market data, splits, $H,B,C,J$.\par
		\noindent\textbf{Output:} $(\widehat{\mathcal F},\widehat\theta)$.\par
		\begin{algorithmic}[1]
			\STATE Initialize $\omega$, $\mathcal U$, and $\mathcal C$.
			\STATE $\mathcal S\gets\operatorname{Init}(D_{\rm fit},D_{\rm search})$.
			\FOR{$m=1,\ldots,B$}
			\STATE $(f,\tau)\gets\operatorname{MaskedRollout}(\omega,\mathcal S)$.
			\STATE $(\mathcal S,R_m)\gets\operatorname{Assess}_{J}(\mathcal S,f)$.
			\STATE Append $\tau$ with terminal reward $R_m$ to $\mathcal U$.
			\STATE Save the pool in $\mathcal C$ at scheduled attempts.
			\IF{buffer ready or $m=B$}
			\STATE Update $\omega$ via Eq.~\eqref{eq:ppo} and clear $\mathcal U$.
			\ENDIF
			\ENDFOR
			\STATE $\widehat{\mathcal F}\gets\operatorname{RefitSelect}
			(\mathcal C,D_{\rm fit}\cup D_{\rm search},D_{\rm val})$.
			\STATE $\widehat\theta\gets\operatorname{Fit}(\widehat{\mathcal F},
			D_{\rm fit}\cup D_{\rm search}\cup D_{\rm val})$.
			\STATE \textbf{return} $(\widehat{\mathcal F},\widehat\theta)$.
		\end{algorithmic}
	\end{algorithm}

	\section{Experiments and Results}
	\label{sec:experiments}
	\subsection{Experimental Setup}
	\label{sec:setup}
	\paragraph{Data.}
	We use daily Chinese A-share observations from a local
Qlib\footnote{\url{https://github.com/microsoft/qlib}}
data provider for CSI300, CSI500, CSI800, and CSI1000.
The inputs are open, high, low, close, volume (OHLCV),
and volume-weighted average price (VWAP).
We fit trial decoders on 2010-2019, score candidate
factors on 2020, select the final pool on 2021,
and evaluate forecasting performance on 2022-2024.
	
	\paragraph{Baselines.}
	We compare VolSDEFactor with ten baselines across five
	methodological categories:
	(1) traditional statistical models, including GARCH(1,1) and
	HAR~\cite{bollerslev1986generalized,corsi2009simple};
	(2) neural network-based models, including
	MLP~\cite{murtagh1991multilayer};
	(3) continuous-time models, including Neural ODE and
	Neural SDE~\cite{chen2018neural,kidger2021neural};
	(4) Transformer-based forecasting models, including Crossformer
	and iTransformer~\cite{zhang2023crossformer,liu2024itransformer};
	and (5) symbolic factor discovery models, including GenePro,
	AlphaQCM, and
	AlphaSAGE~\cite{virgolin2024genepro,zhu2025alphaqcm,chen2026alphasage}.
	All models are evaluated using the same forward volatility target,
	chronological data splits, and evaluation metrics.
	Details of the baseline implementations are provided in the
	supplementary material.
	
	\paragraph{Implementation.}
	VolSDEFactor is implemented in PyTorch~2.13.0 using Python~3.12
	and runs on CPU under macOS. The structure aware Transformer uses two layers, a hidden dimension of 128, and four attention
	heads. PPO is trained with a learning rate of $3\times10^{-4}$.
	The discovery budget, pool capacity, and replacement shortlist
	are set to $B=300$, $C=20$, and $J=5$, respectively, while
	AlphaSAGE and AlphaQCM use 10,000 discovery episodes and a
	pool capacity of 50. 
	The decoder is optimized using Adam
	with a learning rate of $0.05$. The main stochastic experiments
	are conducted using five random seeds. Further
	implementation details and hyperparameter settings are
	provided in the supplementary material.
	
	\paragraph{Metrics.}
	We evaluate forecasting performance using five metrics:
	Information Coefficient (IC), IC Information Ratio (ICIR),
	Rank Information Coefficient (RIC), RIC Information Ratio
	(RICIR), and quasi-likelihood loss (QLIKE).
	IC and RIC measure the mean daily cross-sectional Pearson
	and Spearman correlations between predicted and observed
	volatility, respectively. ICIR and RICIR measure the temporal
	consistency of these correlations by dividing their means
	by the corresponding sample standard deviations without
	annualization. QLIKE evaluates variance forecast
	accuracy~\cite{patton2011volatility}. Higher values of IC, ICIR,
	RIC, and RICIR and lower values of QLIKE indicate better
	forecasting performance. Detailed metric definitions are
	provided in the supplementary material.
	
	\subsection{Forecasting Performance}
	\label{sec:overall_performance}
	
	Table~\ref{tab:main} presents the volatility forecasting results
	across four equity universes. Traditional statistical models
	generally achieve lower correlation metrics than Transformer-based
	models, suggesting the importance of learning nonlinear temporal
	and inter-variable dependencies. Among the symbolic factor discovery
	methods, AlphaQCM achieves competitive performance, whereas GenePro
	and AlphaSAGE generally yield lower predictive accuracy.
	
	VolSDEFactor achieves the highest mean IC and ICIR and the lowest
	QLIKE across all four universes. On CSI300, it outperforms all
	baselines across the five evaluation metrics, with an IC improvement
	of 0.017 over Crossformer. It also ranks among the top three methods
	in RIC and the top two in RICIR across all universes. The QLIKE
	improvements range from 0.047 on CSI800 to 0.097 on CSI1000.
	These results demonstrate that VolSDEFactor achieves competitive
	cross-sectional predictive accuracy while providing more accurate
	estimates of future variance. Notably, these results are achieved
	with fewer formula-discovery attempts and a smaller factor pool
	capacity than AlphaQCM and AlphaSAGE.
	
	\begin{table*}[!t]
		\centering
		\setlength{\tabcolsep}{1pt}
		\renewcommand{\arraystretch}{0.40}
		\fontsize{8}{10}\selectfont
		
		\begin{tabular*}{\textwidth}{@{\extracolsep{\fill}}llrrrrr@{}}
			\toprule
			Model & Dataset & IC $\uparrow$ & RankIC $\uparrow$ & ICIR $\uparrow$ & RankICIR $\uparrow$ & QLIKE $\downarrow$ \\
			\midrule
			\multirow{4}{*}{GARCH(1,1)\textsuperscript{d}} & CSI300 & $0.405$ & $0.416$ & $3.526$ & $3.422$ & $-6.600$ \\
			& CSI500 & $0.373$ & $0.368$ & $3.278$ & $2.919$ & $-6.423$ \\
			& CSI800 & $0.403$ & $0.408$ & $3.998$ & $3.638$ & $-6.535$ \\
			& CSI1000 & $0.350$ & $0.353$ & $4.148$ & $3.738$ & $-6.093$ \\
			\midrule
			\multirow{4}{*}{HAR\textsuperscript{d}} & CSI300 & $0.438$ & $0.467$ & $3.838$ & $3.788$ & $-6.616^{\dagger}$ \\
			& CSI500 & $0.406$ & $0.427$ & $4.133$ & $3.889$ & $-6.475$ \\
			& CSI800 & $0.438$ & $0.459$ & $4.752$ & $4.238$ & $-6.548^{\dagger}$ \\
			& CSI1000 & $0.386$ & $0.408$ & $4.572$ & $4.200$ & $-6.165$ \\
			\midrule
			\multirow{4}{*}{MLP} & CSI300 & $0.417\,(0.006)$ & $0.437\,(0.009)$ & $3.727\,(0.139)$ & $3.915\,(0.122)$ & $-6.588\,(0.015)$ \\
			& CSI500 & $0.407\,(0.003)$ & $0.396\,(0.004)$ & $3.728\,(0.083)$ & $3.393\,(0.083)$ & $-6.475\,(0.011)$ \\
			& CSI800 & $0.409\,(0.004)$ & $0.412\,(0.008)$ & $4.130\,(0.154)$ & $3.832\,(0.158)$ & $-6.508\,(0.020)$ \\
			& CSI1000 & $0.399\,(0.003)$ & $0.392\,(0.004)$ & $4.104\,(0.089)$ & $3.562\,(0.112)$ & $-6.168\,(0.019)$ \\
			\midrule
			\multirow{4}{*}{Neural ODE} & CSI300 & $0.407\,(0.005)$ & $0.423\,(0.007)$ & $3.667\,(0.099)$ & $3.734\,(0.108)$ & $286.980\,(656.370)$ \\
			& CSI500 & $0.412\,(0.008)$ & $0.415\,(0.013)$ & $3.981\,(0.176)$ & $3.700\,(0.198)$ & $-6.469\,(0.052)$ \\
			& CSI800 & $0.426\,(0.005)$ & $0.436\,(0.005)$ & $4.592\,(0.082)$ & $4.312\,(0.086)$ & $-6.527\,(0.052)$ \\
			& CSI1000 & $0.403\,(0.007)$ & $0.405\,(0.008)$ & $4.215\,(0.118)$ & $3.808\,(0.142)$ & $1126.580\,(2532.840)$ \\
			\midrule
			\multirow{4}{*}{Neural SDE} & CSI300 & $0.407\,(0.007)$ & $0.420\,(0.007)$ & $3.661\,(0.087)$ & $3.710\,(0.100)$ & $-6.587\,(0.036)$ \\
			& CSI500 & $0.415\,(0.001)$ & $0.420\,(0.002)$ & $4.077\,(0.015)$ & $3.787\,(0.047)$ & $-6.482\,(0.020)$ \\
			& CSI800 & $0.429\,(0.004)$ & $0.441\,(0.004)$ & $4.569\,(0.102)$ & $4.288\,(0.082)$ & $-6.503\,(0.014)$ \\
			& CSI1000 & $0.405\,(0.005)$ & $0.408\,(0.006)$ & $4.262\,(0.064)$ & $3.887\,(0.062)$ & $-6.180^{\star}\,(0.040)$ \\
			\midrule
			\multirow{4}{*}{iTransformer} & CSI300 & $0.455\,(0.013)$ & $0.480\,(0.013)$ & $4.116\,(0.216)$ & $4.139\,(0.184)$ & $-6.638^{\star}\,(0.027)$ \\
			& CSI500 & $0.460\,(0.010)$ & $0.468\,(0.012)$ & $4.555^{\dagger}\,(0.307)$ & $4.244\,(0.344)$ & $-6.512^{\star}\,(0.034)$ \\
			& CSI800 & $0.463\,(0.010)$ & $0.478\,(0.011)$ & $4.894^{\dagger}\,(0.340)$ & $4.561\,(0.306)$ & $-6.564^{\star}\,(0.018)$ \\
			& CSI1000 & $0.425\,(0.006)$ & $0.445\,(0.008)$ & $4.581\,(0.206)$ & $4.369^{\dagger}\,(0.272)$ & $-6.169^{\dagger}\,(0.027)$ \\
			\midrule
			\multirow{4}{*}{Crossformer} & CSI300 & $0.477^{\star}\,(0.006)$ & $0.500^{\star}\,(0.005)$ & $4.503^{\star}\,(0.072)$ & $4.470^{\dagger}\,(0.027)$ & $-6.610\,(0.053)$ \\
			& CSI500 & $0.464^{\dagger}\,(0.008)$ & $0.478^{\dagger}\,(0.010)$ & $4.628^{\star}\,(0.180)$ & $4.290^{\dagger}\,(0.182)$ & $-6.511^{\dagger}\,(0.024)$ \\
			& CSI800 & $0.479^{\star}\,(0.003)$ & $0.497^{\star}\,(0.002)$ & $5.208^{\star}\,(0.067)$ & $\mathbf{4.882}\,(0.050)$ & $-6.539\,(0.040)$ \\
			& CSI1000 & $0.427^{\dagger}\,(0.006)$ & $0.447^{\dagger}\,(0.009)$ & $4.599^{\dagger}\,(0.121)$ & $4.359\,(0.133)$ & $-6.038\,(0.098)$ \\
			\midrule
			\multirow{4}{*}{GenePro} & CSI300 & $0.215\,(0.036)$ & $0.252\,(0.069)$ & $2.032\,(0.340)$ & $2.231\,(0.500)$ & $-6.339\,(0.019)$ \\
			& CSI500 & $0.347\,(0.007)$ & $0.310\,(0.018)$ & $3.294\,(0.032)$ & $2.874\,(0.032)$ & $-6.350\,(0.003)$ \\
			& CSI800 & $0.231\,(0.012)$ & $0.263\,(0.040)$ & $2.547\,(0.407)$ & $2.485\,(0.540)$ & $-6.304\,(0.005)$ \\
			& CSI1000 & $0.354\,(0.006)$ & $0.350\,(0.011)$ & $3.745\,(0.074)$ & $3.498\,(0.166)$ & $-5.951\,(0.004)$ \\
			\midrule  
			\multirow{4}{*}{AlphaQCM} & CSI300 & $0.476^{\dagger}\,(0.019)$ & $0.498^{\dagger}\,(0.023)$ & $4.285^{\dagger}\,(0.208)$ & $4.570^{\star}\,(0.232)$ & $-6.505\,(0.018)$ \\
			& CSI500 & $0.479^{\star}\,(0.008)$ & $\mathbf{0.493}\,(0.010)$ & $4.445\,(0.188)$ & $4.295^{\star}\,(0.230)$ & $-6.444\,(0.007)$ \\
			& CSI800 & $0.476^{\dagger}\,(0.012)$ & $\mathbf{0.500}\,(0.014)$ & $4.795\,(0.166)$ & $4.705^{\dagger}\,(0.204)$ & $-6.459\,(0.011)$ \\
			& CSI1000 & $0.461^{\star}\,(0.016)$ & $\mathbf{0.483}\,(0.017)$ & $4.725^{\star}\,(0.325)$ & $\mathbf{4.418}\,(0.298)$ & $-6.041\,(0.014)$ \\
			\midrule
			\multirow{4}{*}{AlphaSAGE} & CSI300 & $0.163\,(0.045)$ & $0.171\,(0.042)$ & $1.380\,(0.404)$ & $1.516\,(0.426)$ & $-6.306\,(0.020)$ \\
			& CSI500 & $0.054\,(0.034)$ & $0.018\,(0.051)$ & $0.495\,(0.308)$ & $0.161\,(0.461)$ & $-6.257\,(0.004)$ \\
			& CSI800 & $0.193\,(0.091)$ & $0.151\,(0.089)$ & $1.887\,(1.024)$ & $1.496\,(1.030)$ & $-6.288\,(0.029)$ \\
			& CSI1000 & $0.088\,(0.094)$ & $0.080\,(0.060)$ & $1.038\,(1.185)$ & $0.903\,(0.684)$ & $-5.842\,(0.022)$ \\
			\midrule
			\multirow{4}{*}{\textbf{VolSDEFactor}} & CSI300 & $\mathbf{0.494}\,(0.005)$ & $\mathbf{0.506}\,(0.005)$ & $\mathbf{4.625}\,(0.096)$ & $\mathbf{4.597}\,(0.061)$ & $\mathbf{-6.695}\,(0.003)$ \\
			& CSI500 & $\mathbf{0.484}\,(0.004)$ & $0.486^{\star}\,(0.005)$ & $\mathbf{4.911}\,(0.095)$ & $\mathbf{4.412}\,(0.058)$ & $\mathbf{-6.571}\,(0.001)$ \\
			& CSI800 & $\mathbf{0.485}\,(0.005)$ & $0.491^{\dagger}\,(0.004)$ & $\mathbf{5.252}\,(0.071)$ & $4.791^{\star}\,(0.062)$ & $\mathbf{-6.611}\,(0.003)$ \\
			& CSI1000 & $\mathbf{0.462}\,(0.002)$ & $0.468^{\star}\,(0.002)$ & $\mathbf{4.894}\,(0.113)$ & $4.380^{\star}\,(0.078)$ & $\mathbf{-6.277}\,(0.003)$ \\
			\bottomrule
		\end{tabular*}
		\normalsize
		\caption{Forecasting performance across four equity universes. Stochastic entries report the mean (sample standard deviation) across runs. $^{\rm d}$ denotes a deterministic model. 	\textbf{Bold}, $\star$, and $\dagger$ indicate the best, second-best, and third-best results, respectively, for each metric and universe.}
		\label{tab:main}

	\end{table*}
	
	\subsection{Sensitivity Analysis}
\begin{figure}[!t]
		\centering
		\includegraphics[width=\columnwidth]{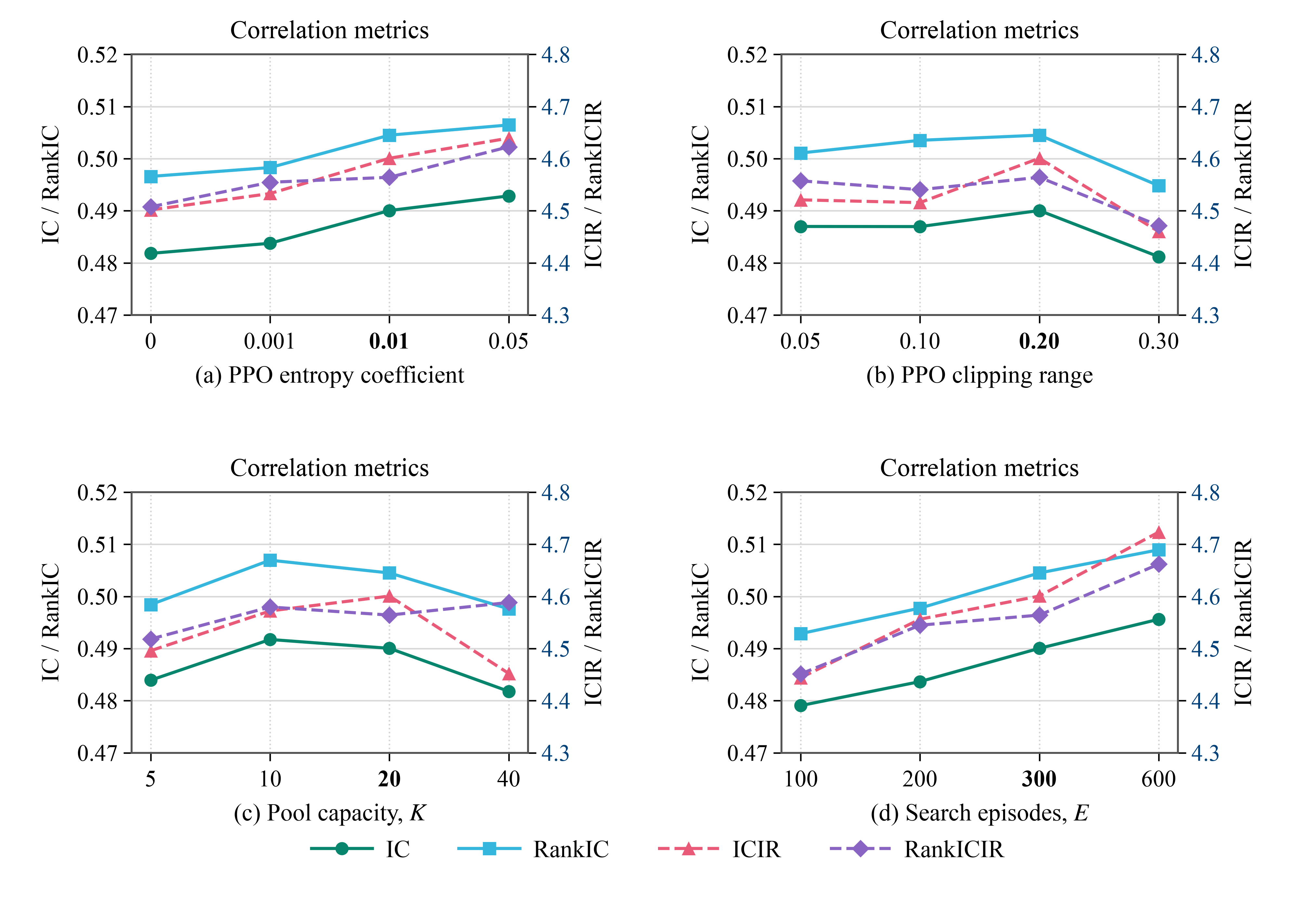}
		\caption{Sensitivity analysis on CSI300 by varying one
			hyperparameter at a time. \textbf{Bold} ticks indicate the reference settings.}
		\label{fig:hpsen}
	\end{figure}

	We examine the sensitivity of VolSDEFactor to the entropy
	coefficient, clipping parameter, pool capacity, and discovery
	budget on CSI300 using a single random seed
	(Fig.~\ref{fig:hpsen}). Increasing the entropy coefficient
	improves all four correlation metrics, while a clipping
	parameter of $0.2$ yields the best performance among the
	tested settings. Pool capacities of 10, 20, and 40 achieve
	the highest IC and RIC, ICIR, and RICIR, respectively,
	indicating that a larger factor pool does not necessarily
	improve forecasting performance. Increasing the discovery
	budget from 100 to 600 attempts improves all four correlation
	metrics, suggesting the benefit of additional formula exploration.
	
	\subsection{Prediction Correlation}
	\label{sec:prediction_patterns}
	
\begin{figure}[!t]
		\centering
		\includegraphics[width=\columnwidth]{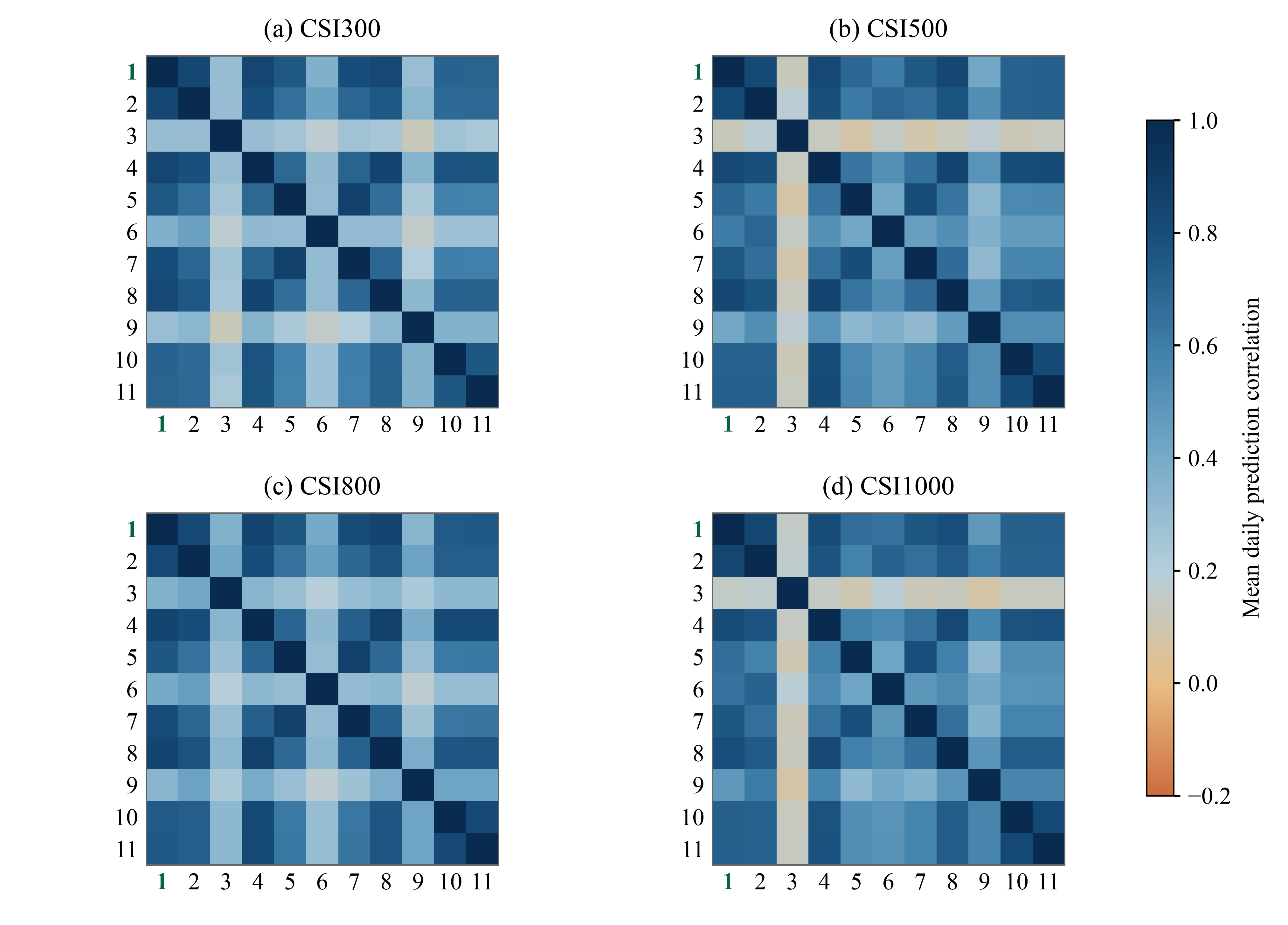}
		\caption{Pairwise mean daily correlations of test volatility
			forecasts across four equity universes. VolSDEFactor appears
			first, followed by the baselines in alphabetical order.}
		\label{fig:prediction_correlations}
	\end{figure}

	Figure~\ref{fig:prediction_correlations} presents the pairwise mean daily correlations between the volatility forecasts of different models. The mean correlation of VolSDEFactor with the ten baselines, averaged over five random seeds, is 0.644, 0.652, 0.670, and 0.659 on CSI300, CSI500, CSI800, and CSI1000, respectively. These results indicate that VolSDEFactor captures common predictive patterns while producing distinct forecasts across all four equity universes.
	
	\subsection{Ablation Study}
	Table~\ref{tab:ablation_csi300} presents the ablation results
	on CSI300 using a single random seed. Replacing the OU decoder
	with a static Gaussian decoder reduces the four correlation
	metrics by 9.4--10.6\% and yields the largest increase in QLIKE,
	indicating the importance of mean-reverting stochastic dynamics.
	Replacing the Transformer with an MLP reduces IC and ICIR by
	0.8\% and 2.4\%, respectively. Removing pool conditioning has
	a smaller effect on IC and RIC but reduces ICIR and RICIR by
	2.0\% and 2.1\%, respectively, suggesting its contribution to
	temporal consistency. Removing relation bias slightly improves
	RICIR but reduces ICIR. The full model achieves the best
	performance on four of the five metrics, with the OU decoder
	providing the largest observed contribution.
	
	\begin{table}[!tb]
		\centering
		\caption{Ablation study on CSI300. Best results are in
			\textbf{bold}. $\uparrow$ and $\downarrow$ indicate that
			higher and lower values are better, respectively.}
		\label{tab:ablation_csi300}
		\begingroup
		\small
		\setlength{\tabcolsep}{2.3pt}
		\renewcommand{\arraystretch}{1.08}
		
		\begin{tabularx}{\columnwidth}{@{}>{\raggedright\arraybackslash}Xccccc@{}}
			\toprule
			Variant & IC $\uparrow$ & RankIC $\uparrow$
			& ICIR $\uparrow$ & RankICIR $\uparrow$ & QLIKE $\downarrow$ \\
			\midrule
			VolSDEFactor & \textbf{0.490} & \textbf{0.505} & \textbf{4.601} & 4.564 & $\mathbf{-6.696}$ \\
			\midrule
			MLP encoder & 0.486 & 0.501 & 4.489 & 4.524 & $-6.687$ \\
			Gaussian decoder & 0.444 & 0.457 & 4.130 & 4.080 & $-6.609$ \\
			w/o pool cond. & 0.488 & 0.502 & 4.511 & 4.470 & $-6.691$ \\
			w/o rel. bias & 0.489 & 0.502 & 4.551 & \textbf{4.595} & $-6.693$ \\
			\bottomrule
		\end{tabularx}
		\endgroup
	\end{table}
\section{Conclusion}
We proposed VolSDEFactor, a framework that integrates symbolic factor discovery with stochastic volatility forecasting. A structure aware Transformer guides factor generation conditioned on the retained pool and fitted decoder coefficients, while a factor conditioned OU decoder models latent log second moments
through mean-reverting stochastic dynamics. The decoder aware assessment procedure guides symbolic discovery according to forecasting performance. Experiments across four equity universes show that VolSDEFactor achieves the highest mean IC and ICIR and the lowest QLIKE among ten baselines, while using fewer discovery attempts and a smaller factor pool capacity than recent symbolic discovery methods. Ablation results identify the OU decoder as the component with the largest observed contribution to forecasting performance. Future work will explore additional markets, longer forecasting horizons, and alternative stochastic dynamics.
	
	\section*{Ethical Statement}
	We used large language models to assist with manuscript editing,
	data visualization, and debugging experimental code.

	\bibliographystyle{named}
	\bibliography{ijcai27}

\end{document}